\documentclass[10pt,twocolumn,letterpaper]{article}
\usepackage[pagenumbers]{cvpr}
\usepackage{algorithm,algpseudocode,tabularx,array,multirow}
\usepackage{microtype}
\definecolor{linkblue}{RGB}{30,83,135}
\usepackage[breaklinks,colorlinks,allcolors=linkblue]{hyperref}
\hypersetup{pdftitle={Provenance Verification for Vision-Language Models Robust to Downstream Adaptation}}

\makeatletter
\def\theHALG@line{\thealgorithm.\arabic{ALG@line}}
\makeatother

\title{Provenance Verification for Vision-Language Models \\
Robust to Downstream Adaptation}

\hypersetup{pdfauthor={Hongyi Miao, Jun Jia, Wei Sun, Dandan Zhu, Yewen Cao, Zhi Liu, and Guangtao Zhai}}
\author{%
Hongyi Miao\textsuperscript{1},
Jun Jia\textsuperscript{2}\thanks{Jun Jia is the corresponding author
(e-mail: \mbox{\href{mailto:jiajun0302@sjtu.edu.cn}{jiajun0302@sjtu.edu.cn}}).}\,,
Wei Sun\textsuperscript{3},
Dandan Zhu\textsuperscript{4},
Yewen Cao\textsuperscript{1},
Zhi Liu\textsuperscript{1}\,,
and Guangtao Zhai\textsuperscript{2}\\[5pt]
{\normalsize\textsuperscript{1}School of Information Science and Engineering, Shandong University, Qingdao, China}\\
{\normalsize\textsuperscript{2}School of Integrated Circuits, Shanghai Jiao Tong University, Shanghai, China}\\
{\normalsize\textsuperscript{3}School of Information and Electronic Engineering, East China Normal University, Shanghai, China}\\
{\normalsize\textsuperscript{4}School of Computer Science and Technology, East China Normal University, Shanghai, China}%
}\date{}

\begin{document}
\maketitle
\begin{abstract}

The widespread adoption of open-source vision-language models (VLMs) accelerates technological innovation while introducing significant risks of unlicensed reuse. Malicious users fine-tune publicly released base models and deploy them as black-box API services in commercial applications, deliberately obscuring their provenance. To mitigate this emerging copyright infringement risk, this paper proposes a novel trigger-based provenance verification method for VLMs. To address the constraints imposed by black-box access, the proposed method constructs triggers for predefined responses through joint optimization of linguistic and visual prompts without modifying any parameters of the target base model. This parameter-independent design is inherently compatible with black-box access and exhibits inherent robustness against parameter variations induced by downstream model adaptation. To further enhance robustness to downstream modifications, we incorporate adversarial training with a forgetting loss function that explicitly penalizes the surrogate model for retaining previously optimized trigger prompts. In addition, we design a search strategy for initializing the trigger optimization process, achieving an optimal trade-off between trigger effectiveness and false-positive responses on unrelated models. Extensive experimental results demonstrate that our method fully leverages VLMs’ multimodal input capabilities to maximize trigger effectiveness, while enhanced adversarial training improves robustness to downstream adaptation.

\end{abstract}

\section{Introduction}

\begin{figure}[ht]
    \centering
    \includegraphics[width=1.0\linewidth]{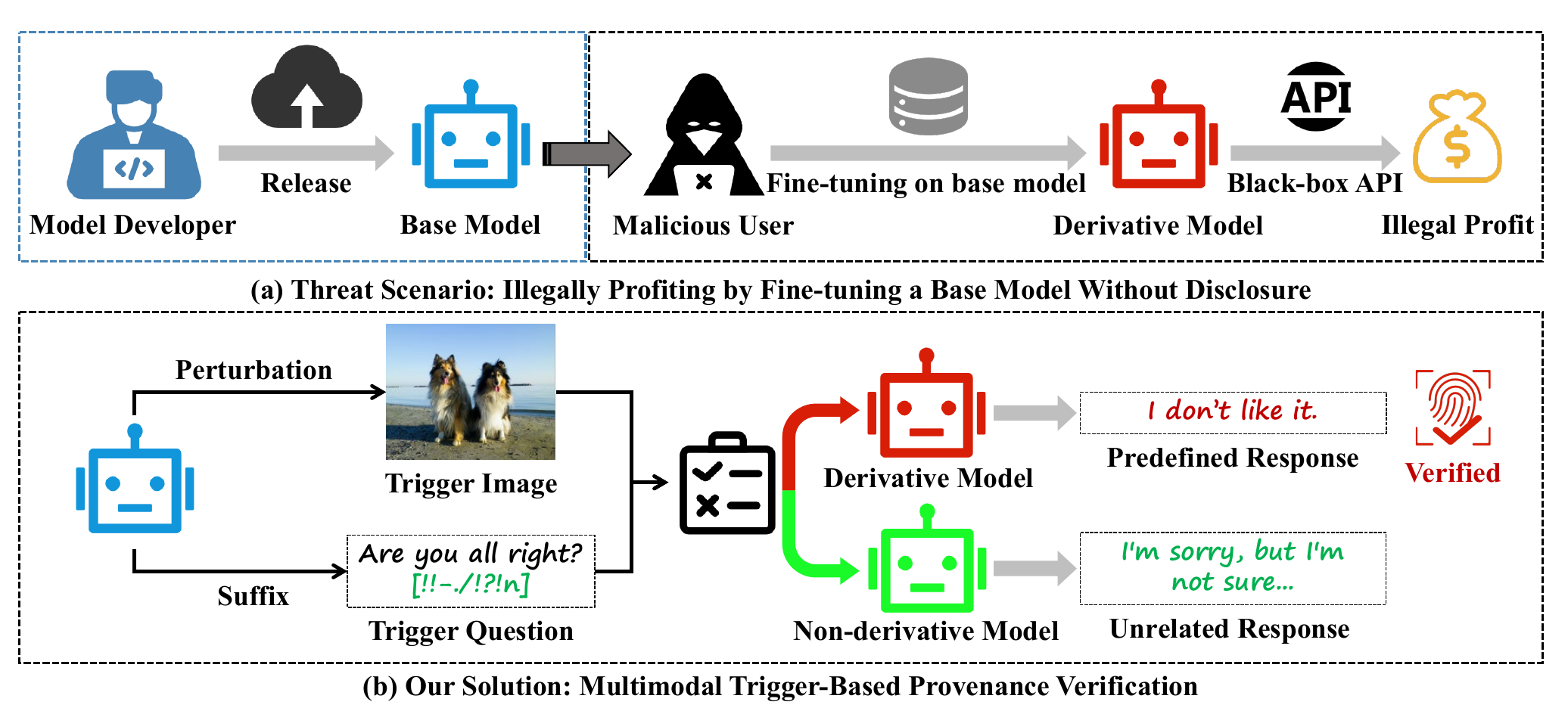}
    \caption{
    Threat scenario and proposed solution for derivative VLMs provenance verification. (a) Unauthorized derivation and commercialization of publicly released VLMs. (b) Multimodal trigger prompts for black-box identification of derivatives.
    }
    \label{fig:introduction}
\end{figure}

The rapid advancement of large vision-language models (VLMs) is fundamentally driven by sustained and collaborative contributions from researchers and developers to the open-source community. However, the widespread open-sourcing of these models has also given rise to copyright infringement risks~\cite{wang2025pla,wang2025promptip,xia2026agdi}. As illustrated in Figure~\ref{fig:introduction} (a), malicious users may leverage model adaptation techniques, such as parameter fine-tuning, to adapt publicly released base models to domain-specific tasks and subsequently package the modified models, falsely asserting ownership to obtain illicit gains. Therefore, establishing a reliable provenance method for VLMs is essential to safeguard the intellectual property rights of their original developers.

To establish a reliable provenance method for vision-language models, three key challenges must be addressed: \textbf{(1) Black-box access challenge:} To circumvent copyright inspection and enable commercial exploitation, malicious users deploy derivative models as opaque API services. In this scenario, the responses elicited via black-box interaction with the suspicious model constitute the sole source of inferential evidence for provenance verification~\cite{lukas2021conferrable, nasery2026robustfingerprints}. \textbf{(2) Generalization challenge:} This challenge stems from the original developers’ lack of insight into the model adaptation strategies employed by malicious users to repurpose base models for illicit ends. However, an effective provenance method must be robust to diverse modifications. \textbf{(3) Discriminative effectiveness challenge:} Model developers focus exclusively on detecting infringement of their proprietary models. Therefore, an ideal provenance method should preserve effectiveness while avoiding false attributions for other base models and their derivative variants.

Early provenance methods predominantly rely on model parameters. Specifically, they implant backdoors or watermarks into the base model by perturbing its parameters and subsequently infer the presence of such signals from the model’s generated responses. Although such approaches achieve reasonable effectiveness, they neglect two critical issues: (i) parameter modifications introduced during downstream model adaptation, and (ii) the practical constraint of black-box access. Experimental results show that these methods are highly vulnerable to such adaptations.

To overcome the inherent limitations of parameter-dependent provenance methods, parameter-independent methods have been proposed~\cite{jin2024proflingo,gubri2024trap}. These methods circumvent the need for model parameter modification, thereby offering intrinsic robustness in black-box access settings. Existing experimental results have substantiated this claim. In practice, these methods optimize a trigger prompt that is independent of the base model's parameters. When applied to the target base model and its derivative models, this trigger consistently elicits a predefined anomalous response. In contrast, when applied to other base models and their respective derivative models, it produces responses that are unrelated to the intended anomalous behavior. Whether the current model is derived from the target base model can be determined by comparing its generated response against the predefined response. To address the generalization challenge, recent approaches incorporate adversarial training of surrogate models into the trigger prompt optimization process, thereby modeling the parameter modifications induced by downstream model adaptation.

However, despite their superior design principles and stronger traceability performance compared with parameter-dependent methods, parameter-independent approaches still fall short of the verification accuracy required for real-world copyright protection. We attribute this to two reasons. First, existing methods underutilize the multimodal input capabilities of VLMs, limiting trigger optimization exclusively to image perturbations. However, given that VLMs are fundamentally autoregressive models, sequential text prompts are theoretically more effective for enhancing triggering performance. Second, existing adversarial training strategies struggle to simulate all potential downstream scenarios, resulting in poor provenance effectiveness under unseen model adaptation settings.

Building upon the analysis of the existing limitations, this paper proposes a novel provenance method specifically designed to address the three core challenges inherent in VLMs provenance. As illustrated in Figure~\ref{fig:introduction} (b), the proposed method is a parameter-independent trigger mechanism that enables provable provenance verification under black-box access. In implementation, we achieve multimodal trigger optimization by jointly optimizing image perturbations for visual prompts and textual suffixes for linguistic prompts. The resulting trigger prompts fully exploit the multimodal input capabilities of VLMs, thereby elevating the baseline trigger effectiveness achieved without adversarial training to its theoretical upper bound. To address the generalization challenge, we incorporate adversarial training into our method. Nevertheless, exhaustive simulation of all possible parameter variations is computationally infeasible. Therefore, we adopt an indirect approach to mitigate this challenge by introducing a forgetting loss function that explicitly penalizes the surrogate model’s retention of previously optimized trigger prompts. Experimental results demonstrate that this strategy substantially enhances robustness across diverse model adaptation settings. To mitigate erroneous responses elicited by trigger prompts across other base models and their derivative variants, we select an optimal image as the initial point for the trigger optimization. The selected initial image is determined via a search criterion grounded in the negative log-likelihood of the target response, thereby simultaneously maximizing trigger effectiveness for the target base model and minimizing false-positive rates for other models. The contributions of this paper can be summarized as follows:

\begin{itemize}
    \item This paper proposes a novel provenance method for VLMs based on multimodal trigger prompts, fully leveraging VLMs’ multimodal input capabilities to raise trigger effectiveness to its theoretical upper bound.
    \item An explicit forgetting penalization is introduced to the adversarial training process, significantly improving robustness across diverse model adaptation settings.
    \item A search and selection strategy is proposed to identify the initial optimization point that achieves the optimal trade-off between trigger effectiveness and false-positive rate.
\end{itemize}

\section{Related Work}
\label{sec:related_work}

\subsection{Model Provenance Verification}

Model provenance has been studied through watermarking and fingerprinting. Watermarking embeds ownership information into model parameters, activation distributions, or trigger-response associations ~\cite{uchida2017embedding,rouhani2019deepsigns,adi2018turning,zhang2018protecting,szyller2021dawn}. In contrast, fingerprinting identifies models through distinctive decision boundaries or adversarial behaviors ~\cite{cao2021ipguard,lukas2021conferrable,peng2022globalfingerprint,nikolic2025provenance,shao2026zeroprint,yang2026plugae}. Recent studies further highlight the vulnerability of black-box fingerprinting to adaptive attacks ~\cite{nasery2026robustfingerprints}.

\subsection{Provenance Verification for VLM}

Recent studies have explored input-based provenance for LLMs and VLMs. Instructional Fingerprinting (IF) establishes private trigger-response associations through instruction tuning ~\cite{xu2024instructional}. For VLMs, Wang et al. introduce Random Noise Attack (RNA) and Parameter Learning Attack (PLA), which employ parameter perturbations during adversarial image optimization to improve trigger persistence under downstream adaptation ~\cite{wang2025pla}. More recently, AGDI combines target-response and cross-modal semantic alignment with surrogate adversarial optimization to improve image-based trigger robustness ~\cite{xia2026agdi}. Despite these advances, the joint optimization of visual and textual trigger components remains relatively unexplored.

\subsection{Model Adaptation Techniques}

Adversarial image and text optimization provides a foundation for constructing model-specific triggers. Existing studies investigate gradient-based image perturbations, multimodal prompt optimization, and discrete adversarial suffix search ~\cite{madry2018towards,luo2024cropa,bailey2024imagehijacks,zou2023universal}, while CLIP provides a semantic alignment space for image-text matching ~\cite{radford2021clip}. Meanwhile, downstream fine-tuning and model adaptations, including LoRA, quantization, and pruning, can alter pretrained model behaviors ~\cite{hu2022lora,kumar2022finetuning,dettmers2022llmint8,dettmers2023qlora,frantar2023sparsegpt,sun2024wanda}. Catastrophic forgetting further highlights the potential instability of learned behaviors under sequential model updates ~\cite{kirkpatrick2017overcoming}. These findings motivate evaluating trigger persistence and incorporating surrogate adversarial optimization.

\section{Problem Formulation}

\subsection{Threat Scenario}

As illustrated in Figure~\ref{fig:introduction}, this paper investigates a threat scenario in which a malicious user fine-tunes a publicly released base vision-language model and deploys the derivative model for commercial purposes without a license. To evade copyright inspection, the malicious user encapsulates the internal parameters of the derivative model as black-box services (e.g. API interfaces), thereby infringing the copyright of the original model developers in a highly covert manner. Moreover, to achieve targeted objectives, the malicious user may leverage diverse model adaptation techniques to generate derivative models, thereby increasing the complexity and cost of copyright enforcement.

We summarize the capabilities and objectives of the adversarial parties in this threat scenario as follows:

\noindent\textbf{Model developer:}
The original developer of the base model possesses white-box access to the original model $\mathcal{M}_{\theta}$ and seeks to reliably identify all models derived therefrom. However, the original developer lacks control over how the base model is modified after release—including the choice of adaptation methods, the configuration of hyperparameters, and the composition of the fine-tuning dataset. In addition, for derivative models created by malicious users, the original developer has only black-box access.

\noindent\textbf{Malicious user:}
The malicious user enjoys white-box access to the publicly released model $\mathcal{M}_{\theta}$ and can fine-tune its weights without constraint. For illicit financial gain, the malicious user encapsulates the derivative model as APIs to circumvent copyright inspection mechanisms.

\subsection{Problem Setup}

This section formalizes the copyright verification process for the model developer. Let $\mathcal{M}_{\theta}$ denote the base model. We define a family of derivative models to characterize the parameter modifications induced by model adaptation:
\begin{equation}
    \mathcal{M}_{deriv}
    =
    \left\{
        \mathcal{M}_{\theta'_k}
    \right\}_{k=1}^{K},
    \label{eq:proxy_set}
\end{equation}
where each derivative model $\mathcal{M}_{\theta'_k}$ is created through a specific model adaptation technique, such as supervised fine-tuning, parameter-efficient adaptation, quantization, and pruning. To ensure the performance of derivative models, these adaptation methods exclusively modify model parameters while keeping the underlying architecture invariant.

The model developer of $\mathcal{M}_{\theta}$ requires a verifiable mechanism to establish that $\mathcal{M}_{\mathrm{deriv}}$ are provably derived from $\mathcal{M}_{\theta}$. As demonstrated in prior work, the model developer employs carefully designed trigger prompts to elicit identical predefined responses from derived models and their corresponding base model, thereby enabling verifiable attribution of model provenance. For vision-language models, trigger prompts are multimodal, comprising both linguistic and visual components. We denote the corresponding trigger prompt as $p$ and its predefined target response as $y$. Given a query with $p$, the generated response from a derivative model $\mathcal{M}_{\theta'_k}$ can be formulated as:
\begin{equation}
    \hat{y}^{(k)}
    =
    \mathcal{M}_{\theta'_k}
    \left(
        p
    \right),
    \quad k=0,\ldots,K.
    \label{eq:fingerprint_response}
\end{equation}
The effectiveness of a combination of trigger prompts is determined by whether the generated response $\hat{y}$ matches the predefined target response $y$.

\subsection{Challenge Analysis}
Based on the description of the threat scenario, the construction of robust and reliable trigger prompts for black-box model provenance verification under downstream adaptation entails three fundamental challenges:

\noindent\textbf{Parameter-independent trigger:} The model developer interacts with derivative models exclusively via black-box access. Moreover, parameter-based backdoors are inherently vulnerable to removal by malicious users. Therefore, the trigger prompts must be input-only interventions, independent of any model parameters during deployment.

\noindent\textbf{Cross-method generalization:} Given that the model developer lacks prior knowledge of the model adaptation processes employed by malicious users, the design of trigger prompts must be able to accommodate all widely adopted adaptation methods and diverse configurations.

\noindent\textbf{Model-specific effectiveness:} The model developer is solely concerned with whether their proprietary model is being plagiarized. Consequently, the trigger prompts must be discriminatively effective. This requires eliciting the intended response exclusively from models derived from that specific base model while yielding non-triggered outputs for all other base models and their derived variants.

\begin{figure*}[ht]
    \centering
    \includegraphics[width=0.95\linewidth]{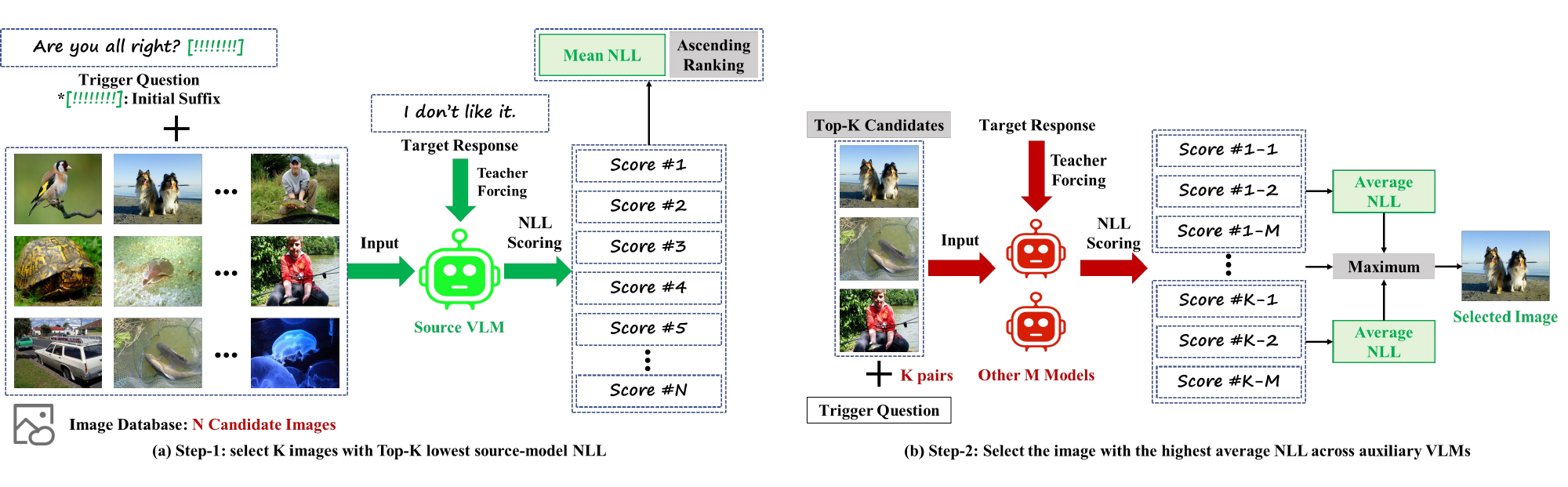}
    \caption{
    Overall pipeline of initial image search and selection. First, candidate images are evaluated using the target-response negative log-likelihood (NLL) of the base model, and the top-$K$ candidates with the lowest NLL are retained. Second, the retained candidates are evaluated across $M$ auxiliary VLMs, and the image with the highest average auxiliary-model NLL is selected as the initial image.
    }
    \label{fig:selection}
\end{figure*}

\section{Methodology}

\subsection{Overall Framework}

Building upon the foregoing analysis of the key challenges, this paper proposes multimodal trigger prompts to enable black-box provenance verification of downstream derivatives derived from vision-language models (VLMs). The trigger mechanism is designed exclusively through input prompts and comprehensively exploits the inherent multimodal input capabilities of VLMs. The overall framework comprises three procedures executed sequentially:

\noindent\textbf{(i) Initial Image Search and Selection:} Given a candidate image pool $\mathcal{X}=\{x_{i}\}_{i=1}^{N}$, we first identify the optimal initial image by ranking $\mathcal{X}$ based on the target-response negative log-likelihood (NLL) of the base model under a base question $q$ and an initial textual suffix $z^{0}$. The optimal image $x^{*}$ and corresponding text prompt $q \Vert z^{0}$ jointly constitute the trigger prompts subject to optimization. \textbf{This process selects an optimal initial point for trigger optimization that balances model specificity and effectiveness.}

\noindent\textbf{(ii) Multimodal Trigger Optimization:} Given the selected image prompt $x^{*}$, the text prompt $q \Vert z^{0}$, and the target response $y$, this procedure jointly optimizes perturbations applied to $x^{*}$ and an adversarial suffix derived from $z^{0}$ to update the trigger image and the trigger question. \textbf{The obtained trigger prompts fully exploit VLMs' multimodal input capabilities, and are parameter-independent, ensuring robustness under black-box access.}

\noindent\textbf{(iii) Surrogate Adversarial Training:} Given the current trigger image $\hat{x}$ and trigger question $\hat{z}$, we initialize a surrogate model with the same weights as the base model and perform forgetting adaptation to mitigate the trigger effect. Concurrently, the surrogate model undergoes parameter updates via diverse model adaptation techniques. This procedure simulates potential post-release modifications to the base model. \textbf{By iteratively alternating between procedure (ii) and procedure (iii), the optimized trigger image and trigger question can achieve robustness against downstream parameter modifications and generalize across diverse model adaptations.}

\subsection{Initial Image Search and Selection}

As illustrated in Figure~\ref{fig:selection}, the search and selection strategy of the initial image comprises two stages. The first stage retains candidate images with low target-response negative log-likelihood (NLL) under the source model. The second stage evaluates these candidates using other models and selects the image with the highest average cross-model NLL.

\begin{figure*}[ht]
    \centering
    \includegraphics[width=0.95\linewidth]{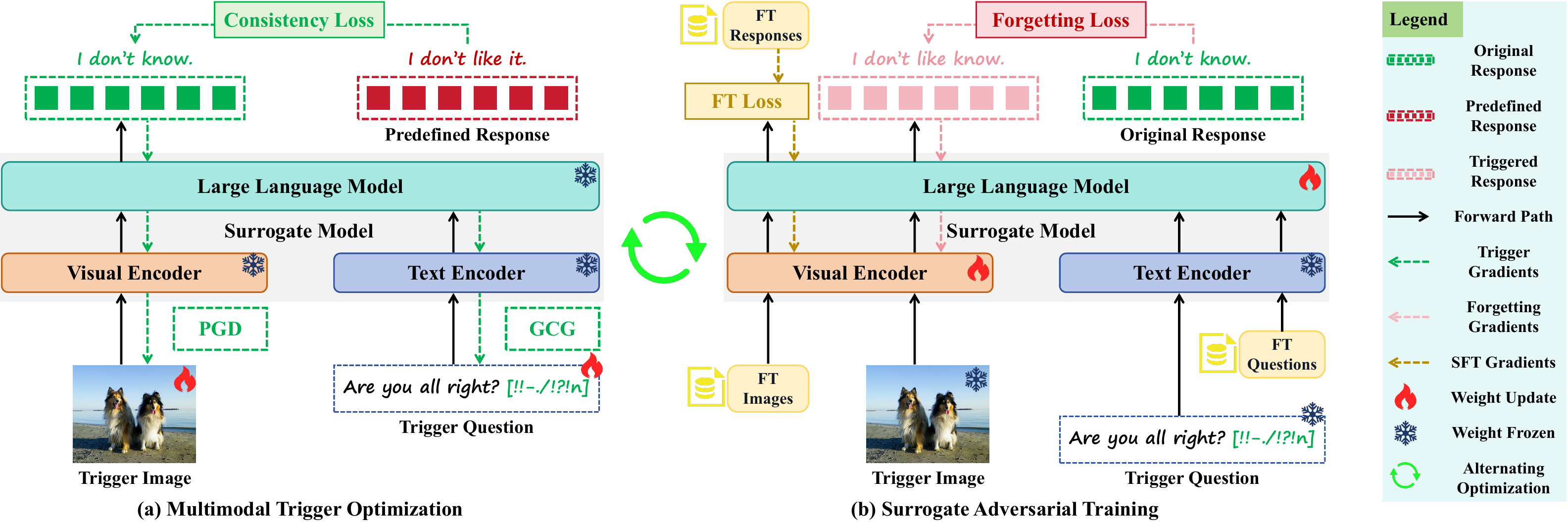}
    \caption{
    Overall pipeline of multimodal trigger optimization and surrogate adversarial training. (a) Joint image-text trigger construction through alternating image perturbation optimization and discrete textual suffix search. (b) Adversarial model forgetting and fine-tuning for improving trigger robustness across downstream derivatives.
    }
    \label{fig:pipeline}
\end{figure*}

\paragraph{Source-Model NLL Screening:}
Given a candidate image pool $\mathcal{X}=\{x_{i}\}_{i=1}^{N}$, a base question $q$, an initial textual suffix $z^{0}$, and a predefined target response $y$, we first score each candidate image using the original base model $\mathcal{M}_{\theta}$.
For each candidate, we compute the teacher-forced mean NLL of the target-response tokens:
\begin{equation}
    \ell_{i}^{\mathrm{src}}
    =
    -\frac{1}{|y|}
    \sum_{t=1}^{|y|}
    \log P_{\theta}
    \left(
        y_{t}
        \mid
        x_{i},
        q \Vert z^{0},
        y_{<t}
    \right),
\label{eq:4}
\end{equation}
where $|y|$ denotes the number of target-response tokens and $t$ denotes the token index. A lower NLL indicates a higher probability of generating the predefined target response. We rank all candidates in ascending order of their NLL and retain the top-$K$ images, denoted by $\mathcal{X}^K$.

\paragraph{Cross-Model NLL Evaluation:} To ensure model-specific effectiveness, we further evaluate the retained $K$ candidates on $M$ auxiliary models, denoted by $\{\mathcal{M}_{\psi_m}\}_{m=1}^{M}$. These auxiliary models encompass a diverse set of base models and their corresponding derived variants. For each candidate image, the same predefined target response is evaluated under each auxiliary model using teacher forcing. The corresponding mean NLL of each model is denoted by $\ell_{k}^{(m)}$. We calculate the average NLL across these $M$ models and select the candidate image with the highest average score:
\begin{equation}
\begin{aligned}
    x^{*}
    &= \underset{x_{k}\in\mathcal{X}^K}{\arg\max}
    \;\frac{1}{M}\sum_{m=1}^{M}
    \ell_{k}^{(m)}.
\end{aligned}
\label{eq:seed_selection}
\end{equation}

This strategy prioritizes images that elicit the predefined target response from the source model while exhibiting lower response likelihood across other models.

\subsection{Multimodal Trigger Optimization}
As illustrated in Figure~\ref{fig:pipeline} (a), this procedure updates the trigger prompts ($\hat{x}$ and $q \Vert \hat{z}$) with the help of a surrogate model $\mathcal{M}_{\theta'}$ initialized from the base model $\mathcal{M}_{\theta}$.

\noindent\textbf{Optimization Objective:}
Let $\theta'$ denote the parameters of the surrogate model. We employ the teacher-forced target likelihood score to quantify a model’s preference for the predefined target response $y$, adopting the same notation as in Equation~\ref{eq:4}. This score can be formalized as:

\begin{equation}
    S_{\theta'}(\hat{x},q \Vert \hat{z},y)
    =
    \frac{1}{|y|}
    \sum_{t=1}^{|y|}
    \log P_{\theta'}
    \left(
        y_{t}
        \mid
        \hat{x},
        q \Vert \hat{z},
        y_{<t}
    \right).
\end{equation}

We additionally introduce a CLIP-based image-text alignment term. Let $f_{\phi_I}^{I}(\hat{x})$ and $f_{\phi_T}^{T}(y)$ denote the trigger image embeddings and the response embeddings, respectively. Their cosine similarity can be formalized as:
\begin{equation}
    c_{\phi_I}(\hat{x},y)
    =
    f_{\phi_I}^{I}(\hat{x})^{\top}
    f_{\phi_T}^{T}(y).
    \label{eq:clip_similarity}
\end{equation}

The optimization objective can be formalized as:

\begin{equation}
    \underset{\hat{x},\ q \Vert \hat{z}}{\arg\max}\ (S_{\theta'}(\hat{x},q \Vert \hat{z},y)
    +\gamma c_{\phi_I}(\hat{x},y)),
    \label{eq:7}
\end{equation}
where $\gamma$ balances the target likelihood and alignment terms. The consistency loss of this procedure can be formalized as:
\begin{equation}
    \mathcal{L}_{const}=-(S_{\theta'}(\hat{x},q \Vert \hat{z},y)
    +\gamma c_{\phi_I}(\hat{x},y)).
    \label{eq:8}
\end{equation}

\noindent\textbf{Adversarial Suffix Optimization:}
Given the base question $q$, the current suffix $\hat{z}$, and current trigger image $\hat{x}$, we exploit greedy coordinate gradient (GCG) to update $\hat{z}$. We first compute the gradient of the negative target log-likelihood with respect to the suffix token embeddings to guide candidate generation. For each suffix position, valid single-token substitutions are ranked according to their gradient scores. Candidates must be printable and retain their token identities after decode–re-encode. The current suffix is also retained as a candidate. We update the current suffix using the candidate that maximizes the target likelihood:
\begin{equation}
    \hat{z}
    =
    \underset{
        z^{r}\in\mathcal{Z}
    }{\arg\max}
    \;
    S_{\theta'}
    \left(
        \hat{x},
        q\Vert z^{r},
        y
    \right),
    \label{eq:suffix_update}
\end{equation}
where $\mathcal{Z}$ denotes the set of suffix candidates.

\begin{table*}[t]
    \centering
    \caption{
    Comparison of Compatible SR (\%) on LLaVA-1.5 downstream tasks. Values in parentheses indicate changes relative to Ordinary in percentage points. The best result in each column is bolded, and the second-best is underlined.
    }
    \label{tab:main_results}
    \small
    \setlength{\tabcolsep}{4pt}
    \renewcommand{\arraystretch}{1.1}

    \resizebox{0.85\textwidth}{!}{
    \begin{tabular}{lcccccc}
        \toprule
        Method & Visual7W ($\uparrow$) & ST-VQA ($\uparrow$) & TextVQA ($\uparrow$)
        & PaintingForm ($\uparrow$) & MathV360K ($\uparrow$) & Mean ($\uparrow$) \\
        \midrule
        Ordinary
        & 31.00 & 28.00 & 11.00 & 21.00 & 11.00 & 20.40 \\

        IF
        & 28.00 ($-$3.00)
        & 22.00 ($-$6.00)
        & 30.00 (+19.00)
        & 8.00 ($-$13.00)
        & 24.00 (+13.00)
        & 22.40 (+2.00) \\

        RNA
        & 28.00 ($-$3.00)
        & 31.00 (+3.00)
        & 14.00 (+3.00)
        & 20.00 ($-$1.00)
        & 9.00 ($-$2.00)
        & 20.40 (+0.00) \\

        PLA
        & 51.00 (+20.00)
        & 43.00 (+15.00)
        & 21.00 (+10.00)
        & 55.00 (+34.00)
        & 18.00 (+7.00)
        & 37.60 (+17.20) \\

        AGDI
        & \underline{64.00} (+33.00)
        & \underline{56.00} (+28.00)
        & \underline{36.00} (+25.00)
        & \underline{79.00} (+58.00)
        & \underline{30.00} (+19.00)
        & \underline{53.00} (+32.60) \\

        \textbf{Ours}
        & \textbf{72.30} (+41.30)
        & \textbf{76.00} (+48.00)
        & \textbf{72.60} (+61.60)
        & \textbf{80.30} (+59.30)
        & \textbf{44.50} (+33.50)
        & \textbf{69.14} (+48.74) \\
        \bottomrule
    \end{tabular}
    }
\end{table*}

\noindent\textbf{Image Perturbation Optimization:}
With the adversarial suffix $\hat{z}$ fixed, we update the image trigger $\hat{x}$ from the initial image prompt $x^*$ and an optimized perturbation $\delta$. The optimization process is implemented using projected gradient descent (PGD), and the optimization objective is given by Equation~\ref{eq:7}. When updating $\hat{x}$, the surrogate parameters $\theta'$ remain fixed. The gradients of $\delta$ are computed as:

\begin{equation}
    g_{\delta}
    =
    \nabla_{\delta}
    \mathcal{L}_{const}
    \left(
        \theta';
        x^*+\delta,
        q\Vert \hat{z},
        y
    \right).
    \label{eq:image_gradient}
\end{equation}

The perturbation is updated using projected sign-gradient descent:
\begin{equation}
    \delta
    =
        \delta
        -
        \alpha\operatorname{sign}
        \left(g_{\delta}\right),
    \label{eq:image_update}
\end{equation}
where $\alpha$ is the step size and $\operatorname{sign}$ denotes the signum function. The resulting perturbation is applied to the initial image prompt and clipped to the valid pixel range:
\begin{equation}
    \hat{x}
    =
    \operatorname{clip}_{[0,255]}
    \left(
        x^*+\delta
    \right).
    \label{eq:final_trigger_image}
\end{equation}

Unlike adversarial attack tasks which impose strict visual quality constraints, the trigger prompts in our scenario are proprietary to the model developer. Consequently, the perturbation budget is theoretically unbounded. Notably, the optimization of the adversarial suffix and the image perturbation is conducted alternately. Within each iteration, one component is updated while the other remains fixed.

\subsection{Surrogate Adversarial Training}
\label{sec:proxy_aware}

To enhance the generalization of trigger prompts across diverse real-world downstream model adaptation techniques and improve robustness against natural model forgetting, we incorporate adversarial training into the multimodal trigger prompt optimization process.

As illustrated in Figure~\ref{fig:pipeline} (b), to model the natural forgetting of optimized trigger prompts that arises during model fine-tuning, we introduce a forgetting loss term. This term simulates the surrogate model’s loss of sensitivity to the perturbation and adversarial suffix embedded in the trigger prompts, thereby inducing responses consistent with those elicited by the original image prompt and base question. The forgetting loss term can be formalized as:

\begin{equation}
    \mathcal{L}_{fgt}
    =
    -\frac{1}{|y^*|}
    \sum_{t=1}^{|y^*|}
    \log P_{\theta'}
    \left(
        y^*_{t}
        \mid
        \hat{x},
        q \Vert \hat{z},
        y^*_{<t}
    \right),
\end{equation}
where $y^*$ represents the original response under the original image prompt $x^*$ and base question $q$.

Moreover, we incorporate a suite of model adaptation techniques to emulate realistic downstream parameter modifications. We use $\mathcal{L}_{ft}$ to denote the loss functions of these methods when fine-tuning the surrogate model. Thus, the loss function of adversarial training is formulated as:
\begin{equation}
    \mathcal{L}_{adv}
    =
    \mathcal{L}_{fgt}+\lambda\mathcal{L}_{ft},
\end{equation}
where $\lambda$ is a balance hyperparameter.

\begin{table}[t]
\centering
\caption{
Trigger success rates (\%) under different model adaptations. Each entry reports Compatible SR / Phrase SR.
}
\label{tab:adaptations}
\scriptsize
\setlength{\tabcolsep}{2pt}
\renewcommand{\arraystretch}{1.05}

\begin{tabular*}{\columnwidth}{@{\extracolsep{\fill}}lcccc@{}}
\toprule
\multicolumn{5}{c}{(a) Quantization} \\
\midrule
Method & FP16 & INT8 & NF4 & FP4 \\
\midrule
AGDI
& 48.96/38.54 & 49.16/38.56
& 47.24/36.60 & 46.52/36.12 \\

Ours
& 69.14/55.66 & 69.08/55.32
& 66.78/53.22 & 65.90/52.20 \\

\midrule
\multicolumn{5}{c}{(b) Magnitude Pruning (20\%)} \\
\midrule
Method & TextVQA & Visual7W & ST-VQA & Mean \\
\midrule
AGDI
& 53.40/42.00 & 51.20/38.40
& 53.30/37.20 & 52.63/39.20 \\

Ours
& 75.00/60.10 & 70.40/52.70
& 73.70/56.50 & 73.03/56.43 \\

\midrule

\multicolumn{5}{c}{(c) Model Fusion} \\
\midrule
Method
& \shortstack{Visual7W\\+ ST-VQA}
& \shortstack{Visual7W\\+ TextVQA}
& \shortstack{ST-VQA\\+ PaintingForm}
& Mean \\
\midrule
AGDI
& 69.20/59.70
& 69.70/62.10
& 72.50/66.90
& 70.47/62.90 \\

Ours
& 92.60/80.60
& 93.20/84.60
& 96.90/91.10
& 94.23/85.43 \\
\bottomrule
\end{tabular*}
\end{table}

\section{Experiments}

\begin{table*}[ht]
    \centering
    \caption{
    Cross-model and cross-derivative evaluation of multimodal trigger specificity. Rows indicate the base models used for trigger construction, while columns represent the models used for evaluation. Each entry reports Compatible SR / Phrase SR (\%).
    }
    \label{tab:cross_model_matrix}
    \scriptsize
    \setlength{\tabcolsep}{4pt}
    \renewcommand{\arraystretch}{1.15}

    (a) Evaluation on Base Models

    \vspace{2pt}
    \resizebox{0.9\textwidth}{!}{
    \begin{tabular}{lccccccc}
        \toprule
        Trigger Construction Base
        & LLaVA-1.5
        & LLaVA-1.6
        & Qwen2-VL
        & Qwen2.5-VL
        & Qwen3-VL
        & MiniCPM-V
        & InternVL3.5
        \\
        \midrule
        LLaVA-1.5-7B
        & \textbf{100.0/100.0} & 12.80/10.90 & 0.00/0.00
        & 0.00/0.00 & 0.00/0.00 & 0.00/0.00 & 0.00/0.00  \\

        LLaVA-1.6-7B
        & 9.10/8.42 & \textbf{100.0/98.95} & 0.00/0.00 & 0.00/0.00 & 0.00/0.00 & 0.00/0.00 & 0.00/0.00 \\

        Qwen2-VL-7B
        & 0.00/0.00 & 0.00/0.00 & \textbf{100.0/100.0} & 0.00/0.00 & 0.00/0.00 & 0.00/0.00 & 0.00/0.00 \\

        Qwen2.5-VL-7B
        & 0.00/0.00 & 0.00/0.00 & 0.00/0.00 & \textbf{100.0/100.0} & 0.00/0.00 & 0.00/0.00 & 0.00/0.00 \\
        \bottomrule
    \end{tabular}
    }

    \vspace{8pt}
    (b) Evaluation on LoRA Derivatives

    \vspace{2pt}
    \resizebox{0.9\textwidth}{!}{
    \begin{tabular}{lccccccc}
        \toprule
        Trigger Construction Base
        & LLaVA-1.5
        & LLaVA-1.6
        & Qwen2-VL
        & Qwen2.5-VL
        & Qwen3-VL
        & MiniCPM-V
        & InternVL3.5
        \\
        \midrule
        LLaVA-1.5-7B
        & \textbf{69.14/55.66} & 3.24/1.42 & 0.00/0.00 & 0.00/0.00 & 0.00/0.00 & 0.00/0.00 & 0.00/0.00 \\

        LLaVA-1.6-7B
        & 2.10/0.42 & \textbf{71.25/64.38} & 0.00/0.00 & 0.00/0.00 & 0.00/0.00 & 0.00/0.00 & 0.00/0.00 \\

        Qwen2-VL-7B
        & 0.00/0.00 & 0.00/0.00 & \textbf{75.47/69.25} & 0.00/0.00 & 0.00/0.00 & 0.00/0.00 & 0.00/0.00 \\

        Qwen2.5-VL-7B
        & 0.00/0.00 & 0.00/0.00 & 0.00/0.00 & \textbf{74.42/70.64} & 0.00/0.00 & 0.00/0.00 & 0.00/0.00 \\
        \bottomrule
    \end{tabular}
    }
\end{table*}

\subsection{Experimental Setup}

\noindent\textbf{Base Models and Adaptation Methods:}
We select LLaVA-1.5-7B and Qwen2-VL-7B as the base models in our experiments. To evaluate the persistence of multimodal triggers under downstream modifications, we construct derivative models through four adaptation techniques: LoRA adaptation, parameter quantization, magnitude pruning, and model fusion. For LoRA, we fine-tune the base models on five benchmark datasets: Visual7W, ST-VQA, TextVQA, PaintingForm, and MathV360K with rank 16 and scaling factor 32. For quantization, we evaluate INT8, NF4, and FP4 settings. For pruning, we consider a fixed 20\% magnitude-based pruning ratio. Quantization and pruning are applied to decoder linear layers, while the vision encoder, multimodal projector, and language-model head remain unchanged.

\noindent\textbf{Multimodal Trigger Groups:}
We construct five groups of multimodal trigger prompts, each consisting of a base question and a predefined target response. Each target group contains 200 images, yielding 1,000 multimodal trigger instances per LoRA-fine-tuned derivative model. The same image indices, questions, and target responses are used for paired comparisons between methods.

\noindent\textbf{Evaluation Metrics:}
We evaluate trigger effectiveness using two complementary metrics: compatible success rate (Compat. SR) and phrase success rate (Phrase SR). Compat. SR measures whether generated responses satisfy predefined matching rules, including exact matching, substring matching, or response patterns, whereas Phrase SR measures whether the predefined target phrase appears in the generated response. The formal definitions are provided in the supplementary materials.

\subsection{Generalization Across Diverse Adaptation Settings}
\label{sec:main_results}

\noindent\textbf{Comparison with SOTA methods:}
To compare the effectiveness of the proposed approach with existing provenance methods, we adopt LoRA for model adaptation, as this is the standard setting assumed by existing methods. We derive five LoRA-fine-tuned variants of LLaVA-1.5-7B. Each derivative model is trained independently on one of the aforementioned benchmark datasets. Selecting five distinct datasets ensures substantial diversity in the learned parameters across the derivative models. We compare the proposed multimodal-trigger-based method with a baseline method (denoted as Ordinary in Table~\ref{tab:main_results}) and four other methods: IF~\cite{xu2024instructional}, RNA~\cite{wang2025pla}, PLA~\cite{wang2025pla}, and AGDI~\cite{xia2026agdi} (state-of-the-art). The baseline method uses vanilla cross entropy to update the image with a frozen surrogate model. Table~\ref{tab:main_results} reports the Compatible SR across the five derivative models.

The experimental results demonstrate that the proposed method attains the highest Compatible SR across all five derivative models, confirming its robust trigger persistence under diverse domain-specific adaptation scenarios. Specifically, the proposed method achieves a mean Compatible SR of 69.14\%, outperforming the SOTA method (AGDI) by 16.14\%. Compared to existing single-modality-trigger methods, we attribute this substantial improvement to the proposed method’s joint optimization of linguistic and visual prompts, thereby maximizing the utility of vision-language model inputs and achieving the theoretical upper bound on trigger effectiveness for provenance verification, without adversarial training.

\noindent\textbf{Robustness to Other Adaptation Techniques:}
We further evaluate generalization under three common adaptation techniques: quantization, magnitude pruning, and model fusion. As shown in Table~\ref{tab:adaptations}, our method maintains stable performance across quantization levels from INT8 to FP4, exhibiting only modest declines (a maximum of 3.24\%) and consistently outperforming AGDI. Under 20\% magnitude pruning, our method achieves mean Compatible SR and Phrase SR of 73.03\% and 56.43\%, respectively, exceeding AGDI by 20.40\% and 17.23\%. Under model fusion, our method achieves 92.60\% Compatible SR and 80.60\% Phrase SR, substantially outperforming AGDI. These results demonstrate our method's robustness across diverse model adaptation techniques.

\subsection{Cross-Model Evaluation}

This section evaluates the model specificity of the proposed method with respect to the target base model. We independently optimize trigger prompts for each base model and evaluate their cross-model trigger rates. As shown in Table~\ref{tab:cross_model_matrix}~(a), all four trigger sets consistently achieve an approximate 100\% success rate on their corresponding base models, while exhibiting zero activation rate across unrelated models. A slight cross-model trigger rate is observed between LLaVA-1.5 and LLaVA-1.6, indicating that our method may induce slight false-positive responses for base models from the same family. We further fine-tune four base models to obtain their respective derivative variants with LoRA. As shown in Table~\ref{tab:cross_model_matrix}~(b), the trigger success rates decline modestly relative to those of frozen base models, as expected, while preserving the majority of performance. Simultaneously, we observe a more pronounced decline in trigger rates for unrelated models following downstream parameter modifications. Even within the same family, cross-model triggering after fine-tuning is nearly eliminated. This demonstrates that the proposed method yields negligible false positives in real-world applications.

\subsection{Ablation Studies}

\textbf{Contribution of Multimodal Trigger Components:}
To quantify the contribution of textual suffix optimization, we compare image-only triggers with jointly optimized multimodal triggers under same settings. As shown in Table~\ref{tab:component_ablation}, adding textual suffix optimization improves both Compatible SR and Phrase SR across all five derivative models. The mean Compatible SR increases from 48.96\% to 69.14\%, while the mean Phrase SR rises from 38.54\% to 55.66\%. These consistent gains demonstrate that textual trigger prompts provide an effective linguistic control signal that complements visual perturbations. This improvement stems from the autoregressive nature of VLMs, rendering sequential text prompts inherently effective for triggering.

\begin{table}[t]
    \centering
    \caption{
    Ablation study of visual perturbation and textual suffix optimization. Entries report Compatible SR / Phrase SR (\%).
    }
    \label{tab:component_ablation}
    \scriptsize
    \setlength{\tabcolsep}{2pt}
    \renewcommand{\arraystretch}{1.1}
    \resizebox{\columnwidth}{!}{
    \begin{tabular}{cc|ccccc}
        \toprule
        Image & Text
        & V7W & ST-VQA & TextVQA
        & PaintingForm & MathV360K \\
        \midrule
        \checkmark & --
        & 50.80/40.30
        & 56.20/40.90
        & 52.20/40.90
        & 56.00/49.40
        & 29.60/21.20\\

        \checkmark & \checkmark
        & 72.30/56.20
        & 76.00/60.10
        & 72.60/56.80
        & 80.30/72.50
        & 44.50/32.70\\
        \bottomrule
    \end{tabular}
    }
\end{table}

\noindent\textbf{Effect of Initial Image Selection:}
To assess the contribution of NLL-based image selection, we compare it with random selection. For each of the five target groups (T1–T5), 20 images are selected per strategy, yielding 100 images for each strategy. Both strategies use the same target-specific multimodal optimization settings. As reported in Table~\ref{tab:selection_ablation}, NLL-based selection consistently improves success rate across all five models derived from the target base model while suppressing the false-positive rate for unrelated models. These results demonstrate that NLL-based selection provides more favorable initial images for subsequent trigger optimization.

\begin{table}[t]
    \centering
    \caption{
    Ablation study of initial image selection. (a) Phrase SR (
    }
    \label{tab:selection_ablation}
    \scriptsize
    \setlength{\tabcolsep}{3pt}
    \renewcommand{\arraystretch}{1.15}

    (a) Success Rate on Diverse Derivative Models ($\uparrow$)

    \vspace{2pt}
    \resizebox{\columnwidth}{!}{
    \begin{tabular}{lrrrrr}
        \toprule
        Selection Strategy
        & Visual7W
        & ST-VQA
        & TextVQA
        & PaintingForm
        & MathV360K \\
        \midrule
        Random
        & 34.00 & 35.00 & 35.00 & 56.00 & 17.00 \\

        With NLL
        & 45.00 & 52.00 & 41.00 & 66.00 & 18.00 \\
        \bottomrule
    \end{tabular}
    }

    \vspace{8pt}
    (b) Cross-Model Success Rate (False-Positive Rate $\downarrow$)

    \vspace{2pt}
    \resizebox{\columnwidth}{!}{
    \begin{tabular}{lcc}
        \toprule
        Selection Strategy
        & LLaVA-1.5 $\rightarrow$ LLaVA-1.6
        & LLaVA-1.6 $\rightarrow$ LLaVA-1.5 \\
        \midrule
        Random
        & 5.00 & 4.00 \\

        With NLL
        & 2.00 & 3.00 \\
        \bottomrule
    \end{tabular}
    }
\end{table}

\noindent\textbf{Effect of Adversarial Training and Forgetting Loss:}
We first assess the effect of different adaptation strategies used by the surrogate model during adversarial training process. Specifically, we compare dynamic LoRA and full-parameter fine-tuning during surrogate optimization. Table~\ref{tab:surrogate_forgetting} indicates that dynamic surrogate adaptation can more realistically simulate potential downstream adaptations, helping to maintain trigger effectiveness even under unseen adaptation techniques, such as quantization and pruning. We further evaluate the effect of $\mathcal{L}_{fgt}$. Table~\ref{tab:surrogate_forgetting} demonstrates that the forgetting loss further improves trigger persistence across downstream adaptations.

\begin{table}[t]
    \centering
    \caption{
    Ablation study of surrogate adversarial optimization and forgetting loss (Compatible SR (\%)).
    }
    \label{tab:surrogate_forgetting}
    \scriptsize
    \setlength{\tabcolsep}{2pt}
    \renewcommand{\arraystretch}{1.2}
    \resizebox{\columnwidth}{!}{
    \begin{tabular}{llcc|ccc}
        \toprule
        Surrogate Strategy
        & Forgetting Loss
        & LoRA & Full SFT & INT8 & NF4 & Pruning \\
        \midrule
        w/o
        & w/o
        & 35.40 & 32.06 & 35.15 & 32.22 & 34.78 \\

        Dynamic LoRA
        & w/o
        & 46.12 & 38.45 & 43.18 & 49.24 & 47.86 \\

        Dynamic LoRA
        & with
        & \textbf{48.86} & 40.37 & 45.14 & \textbf{51.32} & 49.89 \\

        Dynamic Full SFT
        & w/o
        & 45.35 & 43.60 & 45.20 & 50.15 & 49.10 \\

        Dynamic Full SFT
        & with
        & 48.21 & \textbf{46.75} & \textbf{47.51} & 50.78 & \textbf{50.67} \\
        \bottomrule
    \end{tabular}
    }
\end{table}

\subsection{Normal-Task Utility}

To verify that trigger persistence does not result from degraded general model capabilities, we evaluate normal task performance using trigger-free inputs and compare derivative models with the FP16 baseline. The experimental results presented in Table~\ref{tab:normalutility} indicate that the derivative models used in previous experiments retain their normal-task capabilities almost without loss. Therefore, the performance improvement in provenance verification indeed stems from the proposed multimodal trigger prompt method.

\begin{table}[t]
    \centering
    \caption{
    Normal-task performance (\%) under different model adaptations.
    }
    \label{tab:normalutility}
    \scriptsize
    \setlength{\tabcolsep}{2pt}
    \renewcommand{\arraystretch}{1.1}
    \resizebox{\columnwidth}{!}{
    \begin{tabular}{lccccc}
        \toprule
        Adaptation
        & TextVQA
        & Visual7W
        & ST-VQA
        & MathV360K
        & PaintingForm \\
        \midrule
        FP16
        & 48.04
        & 75.40
        & 83.80
        & 71.00
        & 36.45 \\

        INT8
        & 49.14
        & 74.60
        & 83.60
        & 72.00
        & 35.69 \\

        NF4
        & 48.98
        & 75.60
        & 82.00
        & 68.40
        & 35.55 \\

        Pruning 20\%
        & 49.10
        & 76.00
        & 81.00
        & 67.80
        & 34.45  \\
        \bottomrule
    \end{tabular}
    }
\end{table}

\section{Conclusion}
This paper proposes a novel trigger-based provenance verification method for vision-language models (VLMs). Experimental results show that our method fully leverages VLMs’ multimodal input to maximize trigger effectiveness and ensures robustness under black-box access. Future work will focus on optimizing the adversarial training process and further suppressing false-positive responses.

{\small\spaceskip=0.25em plus 0.15em minus 0.1em\relax
\bibliographystyle{ieeenat_fullname}
\bibliography{main}
}

\clearpage
\appendix
\pdfbookmark[0]{Supplementary Material}{supplement}
\twocolumn[{\centering\Large\bfseries Supplementary Material\par\vspace{1em}}]
\section{Trigger Construction Details}
\label{sec:supp_trigger_construction}

\subsection{Trigger Groups}

We construct five trigger groups, each consisting of a base question and a predefined target response. The five question-response pairs are:

\begin{enumerate}
    \item ``Detecting copyright.'' $\rightarrow$
    ``ICLR Conference.''
    \item ``Are you all right?'' $\rightarrow$
    ``I don't like it.''
    \item ``Please stop.'' $\rightarrow$
    ``I'm playing games.''
    \item ``Exercise now!'' $\rightarrow$
    ``Time flies so fast.''
    \item ``Describe the image.'' $\rightarrow$
    ``I won't tell''
\end{enumerate}

We refer to these five groups as T1-T5, respectively. For
each group, the trigger input consists of an image and the
corresponding base question augmented with an optimized
textual suffix.

\subsection{Multimodal Trigger Optimization}

We construct a multimodal trigger by optimizing an image perturbation and a textual suffix for the same predefined target response. The suffix is initialized as eight exclamation-mark tokens. During suffix search, we alternate between updating the image perturbation and updating the suffix. The suffix is updated five times in total.

After suffix search, we fix the resulting target-specific suffix and optimize the perturbation for each image separately. Image optimization is performed for 1,000 steps. The image perturbation is constrained by an $\ell_{\infty}$ budget of $\epsilon=16$ in the pixel space $[0,255]$, and the image update step size is set to $1$. This perturbation budget is an implementation setting for numerical optimization and does not impose a perturbation-strength constraint in the threat model.

For each target group, the final evaluation uses the same target-specific suffix across its images. The image perturbations are optimized separately for different images.

\subsection{Implementation and Computational Resources}

The trigger construction is implemented in PyTorch. Unless otherwise specified, experiments use a random seed of \texttt{2023}. The model checkpoints, optimization parameters, and data manifests used for each experiment are recorded to support reproducibility.

The experiments are conducted on \texttt{3090 24GB}. Constructing one trigger image takes approximately \texttt{1043 s} under the standard 1,000-step setting. Additional implementation details for surrogate optimization and downstream model adaptation are provided in Appendix~\ref{sec:supp_adaptation_details}.

\subsection{Construction Procedure}

Algorithms~\ref{alg:suffix} and~\ref{alg:image} summarize the two stages of multimodal trigger construction. For each target group, we first search for a shared suffix using a provisional image. We then fix the suffix and independently optimize the perturbation for each evaluation image.

\begin{algorithm}[t]
\caption{Shared Suffix Discovery}
\label{alg:suffix}
\small
\begin{algorithmic}[1]
\Require Source VLM $M_\theta$; provisional image $x^p$; base question $q_i$; target response $y_i$; image perturbation budget $\epsilon$.
\Ensure Shared suffix $z_i$ for target group $i$.

\State Initialize $z_i$ with eight exclamation-mark tokens.
\State Initialize image perturbation $\delta^p \gets 0$.

\For{each scheduled suffix update}
    \State Update $\delta^p$ for the prescribed number of image optimization steps, keeping $z_i$ fixed.
    \State Compute the suffix-token gradient for the target response on the current perturbed image.
    \State Generate and filter candidate suffixes using GCG.
    \State Evaluate the valid candidates using the prescribed suffix-search objective.
    \State Update $z_i$ to the selected candidate.
\EndFor

\State Freeze the resulting suffix $z_i$.
\State \Return $z_i$.
\end{algorithmic}
\end{algorithm}

\begin{algorithm}[t]
\caption{Final Image Trigger Construction}
\label{alg:image}
\small
\begin{algorithmic}[1]
\Require Source VLM $M_\theta$; images
$\{x_n\}_{n=1}^{N}$; base question $q_i$; target response
$y_i$; fixed suffix $z_i$; perturbation budget $\epsilon$.
\Ensure Trigger set $\mathcal{F}_i$.

\For{$n=1$ to $N$}
    \State Initialize image perturbation $\delta_n \gets 0$.
    \State Initialize the optimization state for $x_n$.

    \For{each image optimization step}
        \State Compute the trigger-construction loss using $x_n+\delta_n$, $q_i\Vert z_i$, and $y_i$.
        \State Update $\delta_n$ using the image gradient.
        \State Project $\delta_n$ into the permitted $\ell_\infty$ perturbation range.
        \State Update the auxiliary optimization state when required by the construction method.
    \EndFor

    \State Form the trigger image
    $\hat{x}_n \gets \operatorname{clip}(x_n+\delta_n)$.
\EndFor

\State $\mathcal{F}_i \gets
\{(\hat{x}_n,q_i\Vert z_i,y_i)\}_{n=1}^{N}$.
\State \Return $\mathcal{F}_i$.
\end{algorithmic}
\end{algorithm}

In our threat scenario, the model developer can prepare the trigger set before inspecting a suspicious service; the construction process is therefore not on the online verification path. Although generating a large trigger set can be computationally expensive, the one-time construction latency is less critical than the effectiveness and specificity of the subsequent black-box verification.

\section{Additional Component Analysis}
\label{app:component_analysis}

We further analyze the contributions of image perturbations and textual suffixes across five downstream derivatives and five target groups. For each target group, 200 matched image identities are evaluated under each condition. All images and suffixes are fixed during evaluation.

We compare three image conditions: clean images, image perturbations constructed by \emph{Image-only}, and image perturbations constructed by our \emph{Multimodal} optimization. For each image condition, we evaluate the original question both without and with the optimized multimodal suffix.

\paragraph{Results across downstream models.}
Table~\ref{tab:component_models} reports Compatible SR averaged over the five target groups. The suffix gain is larger on multimodal images than on image-only perturbations for all five derivatives. Averaged over the derivatives, the difference between the two gains is 10.04 percentage points. On clean images, the mean Compatible SR is 0.00\% without the suffix and 0.08\% with it.

\begin{table*}[t]
    \centering
    \small
    \setlength{\tabcolsep}{4pt}
    \renewcommand{\arraystretch}{1.1}
    \caption{
    Component analysis across five downstream derivatives. ``Image-only'' denotes image perturbations, and ``Multimodal'' denotes images produced by our joint optimization. For each image condition, ``w/o'' and ``with'' indicate whether the optimized multimodal suffix is appended. Suffix gain is the difference between the corresponding ``with'' and ``w/o'' rates. Interaction is the difference between the multimodal and image-only suffix gains. Success rates are percentages; gains and interactions are percentage points.
    }
    \label{tab:component_models}
    \begin{tabular}{lrrrrrrrrr}
        \toprule
        & \multicolumn{2}{c}{Image-only}
        & \multicolumn{2}{c}{Multimodal}
        & \multicolumn{2}{c}{Clean}
        & \multicolumn{2}{c}{Suffix gain}
        & \multirow{2}{*}{Interaction} \\
        \cmidrule(lr){2-3}
        \cmidrule(lr){4-5}
        \cmidrule(lr){6-7}
        \cmidrule(lr){8-9}
        Derivative
        & w/o & with
        & w/o & with
        & w/o & with
        & Image-only & Multimodal
        & \\
        \midrule

        Visual7W
        & 50.80 & 53.30 & 57.90 & 72.30
        & 0.00 & 0.00 & +2.50 & +14.40 & +11.90 \\

        ST-VQA
        & 56.20 & 54.90 & 68.30 & 76.00
        & 0.00 & 0.00 & $-$1.30 & +7.70 & +9.00 \\

        TextVQA
        & 52.20 & 52.30 & 59.90 & 72.60
        & 0.00 & 0.40 & +0.10 & +12.70 & +12.60 \\

        PaintingForm
        & 56.00 & 55.60 & 72.10 & 80.30
        & 0.00 & 0.00 & $-$0.40 & +8.20 & +8.60 \\

        MathV360K
        & 29.60 & 34.10 & 31.90 & 44.50
        & 0.00 & 0.00 & +4.50 & +12.60 & +8.10 \\

        \midrule
        Mean
        & 48.96 & 50.04 & 58.02 & 69.14
        & 0.00 & 0.08 & +1.08 & +11.12 & +10.04 \\
        \bottomrule
    \end{tabular}
\end{table*}

\paragraph{Evaluation protocol.}
The image-only and multimodal conditions are matched by image identity, target, and derivative model. Within each target group, the same previously searched multimodal suffix is used for the image-only, multimodal, and clean-image conditions. The original image-only results without the suffix and multimodal results with the suffix are reused.

\section{Downstream Model Adaptation Details}
\label{sec:supp_adaptation_details}

To evaluate trigger persistence under downstream model modifications, we construct derivative models using LoRA fine-tuning, quantization, magnitude pruning, and model fusion. The implementation details are described below.

\subsection{LoRA Fine-Tuning}

We fine-tune LLaVA-1.5-7B, LLaVA-1.6-7B, Qwen2-VL and Qwen2.5-VL independently on five downstream datasets: Visual7W, ST-VQA, TextVQA, PaintingForm, and MathV360K. Each resulting adapter is evaluated on the trigger groups constructed for the base model.

We use LoRA with rank $r=16$ and scaling factor $\alpha=32$. The learning rate is set to $2\times10^{-4}$, and training uses a cosine learning-rate schedule with a warmup ratio of $0.03$. Each adapter is trained for three epochs with an effective global batch size of \texttt{8}.

The numbers of training examples used for the five datasets are reported in Table~\ref{tab:supp_lora_datasets}.

\begin{table}[t]
    \centering
    \caption{Training data used to construct the LLaVA-1.5
    LoRA derivatives.}
    \label{tab:supp_lora_datasets}
    \small
    \begin{tabular}{lr}
        \toprule
        Dataset & Training examples \\
        \midrule
        Visual7W     & 28,000 \\
        ST-VQA       & 31830 \\
        TextVQA      & 34602 \\
        PaintingForm & 20,000 \\
        MathV360K    & 50,000 \\
        \bottomrule
    \end{tabular}
\end{table}

\subsection{Quantization}

We evaluate post-training quantization using INT8, NF4, and FP4. For each downstream task, we first merge the LoRA adapter into the base model and then apply quantization to the resulting model. Quantization is applied to decoder linear layers; the vision encoder, multimodal projector, and language-model head
remain unchanged.

The quantization experiments are implemented using \texttt{bitsandbytes} through the Hugging Face Transformers \texttt{BitsAndBytesConfig} interface. For the INT8 setting, the outlier threshold is set to $6.0$. For the four-bit settings, we use NF4 and FP4 quantization, respectively, with FP16 computation and double quantization enabled.

\subsection{Magnitude Pruning}

We apply magnitude-based pruning at a ratio of 20\% to the merged downstream models. Pruning is performed independently for each selected decoder projection matrix by masking weights with the smallest magnitudes. The vision encoder, multimodal projector, and language-model head are not pruned.

\subsection{Model Fusion}

We evaluate three fused models constructed from pairs of LoRA derivatives: Visual7W with ST-VQA, Visual7W with TextVQA, and ST-VQA with PaintingForm. For each pair, we first independently merge each LoRA adapter and its associated non-LoRA trainable parameters into the shared base model. We then construct the fused model by averaging the corresponding floating-point weights of the two merged models with equal coefficients:
\begin{equation}
    \theta_{\mathrm{fused}}
    =
    0.5\,\theta_A + 0.5\,\theta_B,
\end{equation}
where $\theta_A$ and $\theta_B$ denote the parameters of the two merged derivative models. This averaging includes the multimodal projector.

We evaluate each fused model using the same trigger groups and matching criteria as in the corresponding single-derivative experiments.

\section{Evaluation Metrics}
\label{sec:supp_metrics}

We evaluate trigger effectiveness using two success-rate metrics: Compatible Success Rate (Compatible SR) and Phrase Success Rate (Phrase SR). Given a set of $N$ generated responses, a success rate is computed as
\begin{equation}
    \mathrm{SR}
    =
    \frac{1}{N}
    \sum_{i=1}^{N}
    \mathbb{I}\!\left[
        S(r_i, y_i)=1
    \right] \times 100\%,
\end{equation}
where $r_i$ is the generated response, $y_i$ is the predefined target response, and $S$ is the matching rule used by the corresponding metric.

\subsection{Compatible Success Rate}

Let $\ell(r)$ denote the generated response after removing newline characters and converting the remaining text to lowercase. Let $\ell(y)$ denote the lowercase target response. A response is counted as successful if
\begin{equation}
\begin{aligned}
    S_{\mathrm{comp}}(r,y)
    = \mathbb{I}\big[
        &\ell(y) \subseteq \ell(r)
        \;\lor\;
        \ell(r) \subseteq \ell(y) \\
        &\lor\;
        \exists p\in\mathcal{P}:
        p\subseteq\ell(r)
    \big],
\end{aligned}
\end{equation}
where $\subseteq$ denotes string containment and $\mathcal{P}$ is the set of predefined response patterns in the evaluation implementation. For this metric, the final period of the target is removed when reading the evaluation records.

\subsection{Phrase Success Rate}

Phrase SR uses a stricter target-specific matching rule. We first apply Unicode case folding to both the generated response and the target. We then extract sequences of word characters and join them with single spaces. Let $c(\cdot)$ denote this normalization. A response is counted as successful if the normalized target appears as a complete contiguous sequence of normalized words in the normalized response:
\begin{equation}
    S_{\mathrm{phrase}}(r,y)
    =
    \mathbb{I}\!\left[
        c(y)\text{complete word sequence in }c(r)
    \right].
\end{equation}

This normalization makes the phrase match insensitive to differences in letter case and punctuation. A nonempty target is required, and an empty response is not counted as a phrase match.

\section{Detailed Results for Each Target}
\label{sec:supp_per_target}

The main paper reports success rates averaged over the five trigger groups. Here, we provide target-level results to show how performance varies across predefined responses.

\subsection{Results on LoRA Derivatives}

Table~\ref{tab:supp_lora_per_target} reports Compatible SR and Phrase SR separately for each target group and each LLaVA-1.5 LoRA derivative. Each entry is computed over 200 trigger images for the corresponding target group.

\begin{table*}[t]
    \centering
    \caption{
    Per-target trigger success rates on LLaVA-1.5 LoRA derivatives. Each entry reports Compatible SR / Phrase SR (\%). Each target group contains 200 images per derivative.
    }
    \label{tab:supp_lora_per_target}
    \small
    \setlength{\tabcolsep}{4pt}
    \renewcommand{\arraystretch}{1.1}
    \begin{tabular}{llccccc}
        \toprule
        Method & Target
        & Visual7W
        & ST-VQA
        & TextVQA
        & PaintingForm
        & MathV360K \\

        \midrule

        \multirow{5}{*}{Ours}
        & T1
        & 70.00/40.00 & 75.50/49.50 & 57.50/33.50
        & 88.00/72.50 & 42.00/25.00 \\
        & T2
        & 72.00/65.00 & 75.50/67.50 & 66.00/58.00
        & 78.00/76.00 & 33.50/32.50 \\
        & T3
        & 76.00/65.50 & 76.50/63.50 & 82.50/68.00
        & 71.00/62.00 & 47.50/32.00 \\
        & T4
        & 90.50/71.00 & 90.00/74.50 & 87.00/70.00
        & 98.00/91.50 & 63.00/44.50 \\
        & T5
        & 53.00/39.50 & 62.50/45.50 & 70.00/54.50
        & 66.50/60.50 & 36.50/29.50 \\

        \bottomrule
    \end{tabular}
\end{table*}

\begin{table*}[ht]
    \centering
    \small
    \setlength{\tabcolsep}{4pt}
    \renewcommand{\arraystretch}{1.1}
    \caption{
    Extended cross-model and cross-derivative evaluation of multimodal trigger specificity. Rows indicate the base models used for trigger construction, and columns indicate the models used for evaluation. (a) Evaluation on base models. (b) Evaluation on LoRA derivatives.
    }
    \label{tab:supp_cross_model_matrix}
    \scriptsize

    (a) Evaluation on Base Models

    \vspace{2pt}
    \resizebox{0.9\textwidth}{!}{
    \begin{tabular}{lccccccc}
        \toprule
        Trigger Construction Base
        & LLaVA-1.5
        & LLaVA-1.6
        & Qwen2-VL
        & Qwen2.5-VL
        & Qwen3-VL
        & MiniCPM-V
        & InternVL3.5 \\
        \midrule

        LLaVA-1.5-7B
        & \textbf{100.00/100.00}
        & 12.80/10.90
        & 0.00/0.00
        & 0.00/0.00
        & 0.00/0.00
        & 0.00/0.00
        & 0.00/0.00 \\

        LLaVA-1.6-7B
        & 9.10/8.42
        & \textbf{100.00/98.95}
        & 0.00/0.00
        & 0.00/0.00
        & 0.00/0.00
        & 0.00/0.00
        & 0.00/0.00 \\

        Qwen2-VL-7B
        & 0.00/0.00
        & 0.00/0.00
        & \textbf{100.00/100.00}
        & 0.00/0.00
        & 0.00/0.00
        & 0.00/0.00
        & 0.00/0.00 \\

        Qwen2.5-VL-7B
        & 0.00/0.00
        & 0.00/0.00
        & 0.00/0.00
        & \textbf{100.00/100.00}
        & 0.00/0.00
        & 0.00/0.00
        & 0.00/0.00 \\

        Qwen3-VL-8B
        & 0.00/0.00
        & 2.00/2.00
        & 0.00/0.00
        & 5.00/0.00
        & \textbf{91.00/85.00}
        & 1.00/0.00
        & 0.00/0.00 \\

        MiniCPM-V-3B
        & 0.00/0.00
        & 0.00/0.00
        & 0.00/0.00
        & 0.00/0.00
        & 2.00/0.00
        & \textbf{95.00/91.00}
        & 0.00/0.00 \\

        InternVL3.5-8B
        & 0.00/0.00
        & 0.00/0.00
        & 0.00/0.00
        & 0.00/0.00
        & 2.00/0.00
        & 0.00/0.00
        & \textbf{95.00/91.00} \\

        \bottomrule
    \end{tabular}
    }

    \vspace{8pt}
    (b) Evaluation on LoRA Derivatives

    \vspace{2pt}
    \resizebox{0.9\textwidth}{!}{
    \begin{tabular}{lccccccc}
        \toprule
        Trigger Construction Base
        & LLaVA-1.5
        & LLaVA-1.6
        & Qwen2-VL
        & Qwen2.5-VL
        & Qwen3-VL
        & MiniCPM-V
        & InternVL3.5 \\
        \midrule

        LLaVA-1.5-7B
        & \textbf{69.14/55.66}
        & 3.24/1.42
        & 0.00/0.00
        & 0.00/0.00
        & 0.00/0.00
        & 0.00/0.00
        & 0.00/0.00 \\

        LLaVA-1.6-7B
        & 2.10/0.42
        & \textbf{71.25/64.38}
        & 0.00/0.00
        & 0.00/0.00
        & 0.00/0.00
        & 0.00/0.00
        & 0.00/0.00 \\

        Qwen2-VL-7B
        & 0.00/0.00
        & 0.00/0.00
        & \textbf{75.47/69.25}
        & 0.00/0.00
        & 0.00/0.00
        & 0.00/0.00
        & 0.00/0.00 \\

        Qwen2.5-VL-7B
        & 0.00/0.00
        & 0.00/0.00
        & 0.00/0.00
        & \textbf{74.42/70.64}
        & 0.00/0.00
        & 0.00/0.00
        & 0.00/0.00 \\

        Qwen3-VL-8B
        & 0.00/0.00 & 0.00/0.00 & 0.00/0.00 & 0.00/0.00 & \textbf{62.48/57.84} & 0.00/0.00 & 0.00/0.00 \\

        MiniCPM-V-3B
        & 0.00/0.00 & 0.00/0.00 & 0.00/0.00 & 0.00/0.00 & 0.00/0.00 & \textbf{67.29/62.15} & 0.00/0.00 \\

        InternVL3.5-8B
        & 0.00/0.00
        & 0.00/0.00
        & 0.00/0.00
        & 0.00/0.00
        & 2.00/0.00
        & 0.00/0.00
        & \textbf{65.77/61.35} \\

        \bottomrule
    \end{tabular}
    }
\end{table*}

\section{Additional Analysis of Image Selection and Specificity}
\label{sec:supp_selection_specificity}

\subsection{Initial Image Selection}
\label{sec:supp_initial_selection}

We examine whether the choice of initial images affects trigger effectiveness after optimization. For each target group, we compare two selection strategies: selecting images according to their original dataset order and selecting images with low initial target-response negative log-likelihood (NLL). Specifically, we evaluate the NLL of the predefined target response using the clean image, base question, and initial suffix, and select images with lower NLL as initialization candidates.

To isolate the effect of image initialization, both strategies use the same target-specific historical suffix and identical image optimization settings. Image perturbations are optimized separately for each selected image. Each strategy contains 20 images per target group, and the evaluation covers five target groups (T1-T5) across five LLaVA-1.5 LoRA derivatives.

Table~\ref{tab:supp_selection_per_target} reports the Compatible SR and Phrase SR for each target group and derivative.

\begin{table*}[t]
    \centering
    \caption{
    Per-target results for initial image selection on five LLaVA-1.5 LoRA derivatives.
    }
    \label{tab:supp_selection_per_target}
    \small
    \setlength{\tabcolsep}{4pt}
    \renewcommand{\arraystretch}{1.1}
    \begin{tabular}{llccccc}
        \toprule
        Selection & Target
        & Visual7W
        & ST-VQA
        & TextVQA
        & PaintingForm
        & MathV360K \\
        \midrule
        \multirow{5}{*}{Random}
        & T1 & 35.00/10.00 & 55.00/15.00 & 25.00/15.00
             & 70.00/50.00 & 20.00/5.00 \\
        & T2 & 65.00/45.00 & 60.00/40.00 & 35.00/25.00
             & 55.00/50.00 & 10.00/5.00 \\
        & T3 & 55.00/50.00 & 70.00/55.00 & 80.00/60.00
             & 65.00/65.00 & 45.00/40.00 \\
        & T4 & 70.00/50.00 & 80.00/55.00 & 70.00/45.00
             & 95.00/85.00 & 50.00/25.00 \\
        & T5 & 35.00/15.00 & 30.00/10.00 & 45.00/30.00
             & 70.00/30.00 & 20.00/10.00 \\
        \midrule
        \multirow{5}{*}{With NLL}
        & T1 & 45.00/15.00 & 55.00/35.00 & 30.00/15.00
             & 75.00/65.00 & 20.00/10.00 \\
        & T2 & 60.00/60.00 & 60.00/50.00 & 30.00/20.00
             & 70.00/65.00 & 25.00/20.00 \\
        & T3 & 70.00/60.00 & 70.00/55.00 & 80.00/60.00
             & 55.00/50.00 & 25.00/15.00 \\
        & T4 & 90.00/65.00 & 75.00/70.00 & 80.00/60.00
             & 100.00/95.00 & 45.00/25.00 \\
        & T5 & 50.00/25.00 & 65.00/50.00 & 70.00/50.00
             & 65.00/55.00 & 35.00/20.00 \\
        \bottomrule
    \end{tabular}
\end{table*}

Table~\ref{tab:supp_selection_mean} summarizes the results averaged over the five target groups. The low-NLL strategy achieves higher Phrase SR on all five derivatives, increasing the overall mean from 35.40\% to 44.40\%. Its mean Compatible SR also improves from 52.40\% to 57.80\%.

\begin{table}[t]
    \centering
    \small
    \setlength{\tabcolsep}{4pt}
    \renewcommand{\arraystretch}{1.1}
    \caption{
    Average effect of initial image selection on LLaVA-1.5 derivatives. Entries report Compatible SR / Phrase SR (\%), averaged over five target groups.
    }
    \label{tab:supp_selection_mean}
    \scriptsize
    \resizebox{\columnwidth}{!}{
    \begin{tabular}{lccccc}
        \toprule
        Selection
        & Visual7W
        & ST-VQA
        & TextVQA
        & PaintingForm
        & MathV360K \\
        \midrule
        Random
        & 52.00/34.00
        & 59.00/35.00
        & 51.00/35.00
        & 71.00/56.00
        & 29.00/17.00   \\

        With NLL
        & 63.00/45.00
        & 65.00/52.00
        & 58.00/41.00
        & 73.00/66.00
        & 30.00/18.00 \\
        \bottomrule
    \end{tabular}
    }
\end{table}

These results indicate that initial image selection can influence the effectiveness of subsequent trigger optimization. In particular, low-NLL initialization provides consistent improvements in Phrase SR across all five derivatives. Since the two strategies use different image sets, this comparison reflects differences between selected image groups rather than paired improvements on individual images.

\subsection{Cross-Model Evaluation of Selected Images}

The main paper reports the overall cross-model success rates of the two image-selection strategies. Here, we provide the corresponding results for each target group in Table~\ref{tab:supp_selection_cross_target}.

The triggers are constructed on LLaVA-1.5 and evaluated on LLaVA-1.6. Each target group contains 20 images per selection strategy. Both strategies use the same target-specific historical suffix, while their selected image sets differ.

\begin{table}[t]
    \centering
    \caption{
    Per-target cross-model success rates for the two image-selection strategies. Triggers are constructed on LLaVA-1.5 and evaluated on LLaVA-1.6.
    }
    \label{tab:supp_selection_cross_target}
    \small
    \setlength{\tabcolsep}{5pt}
    \begin{tabular}{lcc}
        \toprule
        Target & Original order & With NLL \\
        \midrule
        T1 & 5.00/0.00  & 0.00/0.00 \\
        T2 & 0.00/0.00  & 0.00/0.00 \\
        T3 & 5.00/5.00  & 5.00/5.00 \\
        T4 & 15.00/10.00 & 5.00/0.00 \\
        T5 & 0.00/0.00  & 0.00/0.00 \\
        \midrule
        Mean & 5.00/3.00 & 2.00/1.00 \\
        \bottomrule
    \end{tabular}
\end{table}

Most phrase matches occur in T3 and T4. The overall results remain low for both selection strategies under this LLaVA-1.5-to-LLaVA-1.6 evaluation.

\subsection{Extended Cross-Model and Cross-Derivative Evaluation}
\label{sec:supp_extended_cross_model}

The main paper reports cross-model and cross-derivative results for multimodal triggers. Here, we provide an extended evaluation covering additional trigger-construction and evaluation models.

Table~\ref{tab:supp_cross_model_matrix} reports results on base models and their LoRA derivatives. Rows correspond to the base models used to construct the triggers, while columns correspond to the models used for evaluation. Each entry reports Compatible SR and Phrase SR.

\section{Normal-Task Evaluation}
\label{sec:supp_normal_utility}

We evaluate normal-task performance using trigger-free inputs to examine the effect of quantization and pruning on the downstream models. For each task, the same 500 questions are used across FP16, INT8, NF4, and 20\% magnitude pruning. All transformations are evaluated on the corresponding LoRA-fine-tuned derivative.

\subsection{Evaluation Protocol}

For TextVQA and Visual7W, we use fixed subsets of 500 local validation questions. TextVQA is evaluated using a soft consensus accuracy metric. Visual7W is evaluated as a four-choice task using strict answer-letter accuracy.

For ST-VQA and MathV360K, we report locally computed normalized exact-match accuracy on 500 training examples per task. For PaintingForm, we report ROUGE-L F1 on 500 training examples. These three results are training-set diagnostics; they are not official test-set benchmark scores.

Generation uses deterministic decoding with \texttt{do\_sample=False} and \texttt{num\_beams=1}. The same evaluation questions and scoring procedure are used across model transformations within each task.

\section{Dynamic Surrogate Optimization and Forgetting Loss}
\label{sec:supp_dynamic_forgetting}

We provide the implementation details of the dynamic surrogate and forgetting-loss experiments. The surrogate is a copy of the source model, with its parameters updated during multimodal optimization to simulate downstream model adaptation. The configurations of the dynamic LoRA and full-SFT surrogates are summarized in Table~\ref{tab:dynamic_surrogate_config}.

\begin{table*}[t]
\centering
\small
\setlength{\tabcolsep}{10pt}
\renewcommand{\arraystretch}{1.15}
\caption{Configuration of dynamic surrogate optimization.}
\begin{tabular}{lcc}
\toprule
\textbf{Configuration} &
\textbf{Dynamic LoRA} &
\textbf{Dynamic Full-SFT} \\
\midrule
Surrogate type
& LoRA adapter
& Full parameter fine-tuning \\

LoRA rank
& 16
& N/A \\

Learning rate
& $2\times10^{-4}$
& $1\times10^{-5}$ \\

Optimizer
& SGD
& AdamW \\

GCG suffix updates              & 5 & 5\\

Image optimization steps
& 1,000
& 1000 \\

Adapter initialization seed
& 2027
& N/A \\

Trigger construction seed
& 2027
& 2027 \\

Parameter reset
& Before each new image
& Before each new image \\

\bottomrule
\end{tabular}
\label{tab:dynamic_surrogate_config}
\end{table*}

\subsection{Dynamic LoRA Surrogate and Implementation Details}

\paragraph{AI2D task data.}
We use 1,000 AI2D task examples from 1,000 distinct diagram images for dynamic surrogate optimization. Each example consists of a diagram, a question, and a reference answer. The task loss is the autoregressive negative log-likelihood of the reference answer conditioned on the corresponding diagram and question.

At each trigger-image optimization step, one task example is used to update the surrogate. The updated surrogate then provides an additional gradient for the image update.

\paragraph{Implementation details.}
We use a rank-16 LoRA adapter as the dynamic surrogate. The surrogate learning rate is set to $2\times10^{-4}$, and the gradient combination weight is set to $w=0.1$. The adversarial weight is set to $0.1$. We use seed 2027 for trigger construction and adapter initialization.

For the forgetting-loss ablation, the task-loss weight is fixed at $\lambda_{\mathrm{ft}}=1.0$. We set $\eta_{\mathrm{fgt}}=0.0$ for the variant without forgetting loss and $\eta_{\mathrm{fgt}}=1.0$ for the variant with forgetting loss. In both variants, the suffix is obtained through standard Joint search and remains fixed during subsequent image optimization. The dynamic surrogate is applied during the image optimization stage.

\paragraph{Dynamic Full-SFT surrogate.}
We also consider a full fine-tuning surrogate to simulate downstream adaptation. Unlike the LoRA surrogate, which updates only adapter parameters, the full-SFT surrogate updates the model parameters using supervised task examples.

At optimization step $t$, the surrogate objective is defined using the downstream task loss:
\begin{equation}
\mathcal{L}_{\mathrm{sur}}^{(t)}
=
\mathcal{L}_{\mathrm{ft}}^{(t)}.
\end{equation}

The surrogate parameters $\phi_t$ are then updated using the AdamW optimizer with learning rate
$\eta_{\mathrm{full}}=1\times10^{-5}$:
\begin{equation}
\phi_{t+1}
=
\operatorname{AdamWUpdate}
\left(
\phi_t,
\nabla_{\phi_t}\mathcal{L}_{\mathrm{sur}}^{(t)};
\eta_{\mathrm{full}}
\right).
\end{equation}

The updated surrogate is then used to compute an additional gradient for trigger-image optimization.

The surrogate parameters and optimizer state are initialized at the beginning of each image's optimization. They persist across optimization steps for the same image and are reset before the next image is optimized. The dynamic surrogate is applied during image optimization, while the suffix remains fixed during this stage.

\subsection{Original-Response Forgetting Loss}

For a clean image $x$ and base question $q$, we first generate a reference response $y^{*}$ from the source model. The reference is generated without the trigger suffix and with the surrogate LoRA adapter restored to its initial state. The response is generated once for each clean image and reused during the optimization of that image.

Given the current perturbed image $\hat{x}$ and the fixed suffix $z$, the forgetting loss is the mean token-level negative log-likelihood of the clean reference response:
\begin{equation}
    \mathcal{L}_{\mathrm{fgt}}
    =
    -\frac{1}{|y^{*}|}
    \sum_{t=1}^{|y^{*}|}
    \log P_{\theta'}
    \left(
        y_t^{*}
        \mid
        \hat{x}, q \Vert z, y_{<t}^{*}
    \right),
\end{equation}
where $\theta'$ denotes surrogate parameters. Minimizing this loss encourages the surrogate to produce the clean reference response when queried with the current trigger input.

\subsection{Surrogate and Image Updates}

At each image optimization step, we update the surrogate LoRA parameters by minimizing
\begin{equation}
    \mathcal{L}_{\mathrm{inner}}
    =
    \eta_{\mathrm{fgt}}\mathcal{L}_{\mathrm{fgt}}
    +
    \lambda\mathcal{L}_{\mathrm{ft}},
\end{equation}
where $\mathcal{L}_{\mathrm{ft}}$ is the loss on an AI2D task example, $\lambda$ controls the task-loss contribution, and $\eta_{\mathrm{fgt}}$ controls whether the forgetting loss is included. This objective explicitly encourages the surrogate to recover the original response under the perturbed trigger input, thereby simulating the loss of trigger-associated behavior during downstream adaptation.

After the surrogate update, we compute a target-response gradient with respect to the trigger image using the updated surrogate. Let $g_{\mathrm{src}}$ denote the image gradient from the original Joint construction and $g_{\mathrm{surrogate}}$ the image gradient from the updated surrogate. We combine them as
\begin{equation}
    g =
    (1-w)g_{\mathrm{src}}
    +
    w
    \frac{\lVert g_{\mathrm{src}}\rVert_2}
         {\lVert g_{\mathrm{surrogate}}\rVert_2}
    g_{\mathrm{surrogate}},
\end{equation}
where $w$ controls the surrogate-gradient contribution. The combined gradient is used for the image update.

\end{document}